\documentclass[10pt]{article}
\usepackage[T1]{fontenc}
\makeatletter

\usepackage[verbose=true,letterpaper]{geometry}
\AtBeginDocument{
  \newgeometry{
    textheight=9in,
    textwidth=6.5in,
    top=1in,
    headheight=14pt,
    headsep=25pt,
    footskip=30pt
  }
}

\newcommand{\headeright}{A Preprint}
\newcommand{\undertitle}{A Preprint}
\newcommand{\shorttitle}{\@title}

\usepackage{fancyhdr}
\fancyheadoffset{0pt}
\def\keywordname{{\bfseries \emph{Keywords}}}%
\def\keywords#1{\par\addvspace\medskipamount{\rightskip=0pt plus1cm
\def\and{\ifhmode\unskip\nobreak\fi\ $\cdot$
}\noindent\keywordname\enspace\ignorespaces#1\par}}

\renewcommand{\normalsize}{%
  \@setfontsize\normalsize\@xpt\@xipt
  \abovedisplayskip      7\p@ \@plus 2\p@ \@minus 5\p@
  \abovedisplayshortskip \z@ \@plus 3\p@
  \belowdisplayskip      \abovedisplayskip
  \belowdisplayshortskip 4\p@ \@plus 3\p@ \@minus 3\p@
}
\normalsize
\renewcommand{\small}{%
  \@setfontsize\small\@ixpt\@xpt
  \abovedisplayskip      6\p@ \@plus 1.5\p@ \@minus 4\p@
  \abovedisplayshortskip \z@  \@plus 2\p@
  \belowdisplayskip      \abovedisplayskip
  \belowdisplayshortskip 3\p@ \@plus 2\p@   \@minus 2\p@
}
\renewcommand{\footnotesize}{\@setfontsize\footnotesize\@ixpt\@xpt}
\renewcommand{\scriptsize}{\@setfontsize\scriptsize\@viipt\@viiipt}
\renewcommand{\tiny}{\@setfontsize\tiny\@vipt\@viipt}
\renewcommand{\large}{\@setfontsize\large\@xiipt{14}}
\renewcommand{\Large}{\@setfontsize\Large\@xivpt{16}}
\renewcommand{\LARGE}{\@setfontsize\LARGE\@xviipt{20}}
\renewcommand{\huge}{\@setfontsize\huge\@xxpt{23}}
\renewcommand{\Huge}{\@setfontsize\Huge\@xxvpt{28}}

\providecommand{\section}{}
\renewcommand{\section}{%
  \@startsection{section}{1}{\z@}%
                {-2.0ex \@plus -0.5ex \@minus -0.2ex}%
                { 1.5ex \@plus  0.3ex \@minus  0.2ex}%
                {\large\bf\raggedright}%
}
\providecommand{\subsection}{}
\renewcommand{\subsection}{%
  \@startsection{subsection}{2}{\z@}%
                {-1.8ex \@plus -0.5ex \@minus -0.2ex}%
                { 0.8ex \@plus  0.2ex}%
                {\normalsize\bf\raggedright}%
}
\providecommand{\subsubsection}{}
\renewcommand{\subsubsection}{%
  \@startsection{subsubsection}{3}{\z@}%
                {-1.5ex \@plus -0.5ex \@minus -0.2ex}%
                { 0.5ex \@plus  0.2ex}%
                {\normalsize\bf\raggedright}%
}
\providecommand{\paragraph}{}
\renewcommand{\paragraph}{%
  \@startsection{paragraph}{4}{\z@}%
                {1.5ex \@plus 0.5ex \@minus 0.2ex}%
                {-1em}%
                {\normalsize\bf}%
}
\providecommand{\subparagraph}{}
\renewcommand{\subparagraph}{%
  \@startsection{subparagraph}{5}{\z@}%
                {1.5ex \@plus 0.5ex \@minus 0.2ex}%
                {-1em}%
                {\normalsize\bf}%
}

\newlength{\@abovecaptionskip}
\newlength{\@belowcaptionskip}

\renewenvironment{table}
  {\setlength{\abovecaptionskip}{\@belowcaptionskip}%
   \setlength{\belowcaptionskip}{\@abovecaptionskip}%
   \@float{table}}
  {\end@float}

\renewcommand{\footnoterule}{\kern-3\p@ \hrule width 12pc \kern 2.6\p@}
\def\@listi  {\leftmargin\leftmargini}
\def\@listii {\leftmargin\leftmarginii
              \labelwidth\leftmarginii
              \advance\labelwidth-\labelsep
              \topsep  2\p@ \@plus 1\p@    \@minus 0.5\p@
              \parsep  1\p@ \@plus 0.5\p@ \@minus 0.5\p@
              \itemsep \parsep}
\def\@listiii{\leftmargin\leftmarginiii
              \labelwidth\leftmarginiii
              \advance\labelwidth-\labelsep
              \topsep    1\p@ \@plus 0.5\p@ \@minus 0.5\p@
              \parsep    \z@
              \partopsep 0.5\p@ \@plus 0\p@ \@minus 0.5\p@
              \itemsep \topsep}
\def\@listiv {\leftmargin\leftmarginiv
              \labelwidth\leftmarginiv
              \advance\labelwidth-\labelsep}
\def\@listv  {\leftmargin\leftmarginv
              \labelwidth\leftmarginv
              \advance\labelwidth-\labelsep}
\def\@listvi {\leftmargin\leftmarginvi
              \labelwidth\leftmarginvi
              \advance\labelwidth-\labelsep}

\providecommand{\maketitle}{}
\renewcommand{\maketitle}{%
  \par
  \begingroup
    \renewcommand{\thefootnote}{\fnsymbol{footnote}}
    \long\def\@makefntext##1{%
      \parindent 1em\noindent
      \hbox to 1.8em{\hss $\m@th ^{\@thefnmark}$}##1
    }
    \thispagestyle{empty}
    \@maketitle
    \@thanks
  \endgroup
  \let\maketitle\relax
  \let\thanks\relax
}

\newcommand{\@toptitlebar}{
  \hrule height 2\p@
  \vskip 0.25in
  \vskip -\parskip%
}
\newcommand{\@bottomtitlebar}{
  \vskip 0.29in
  \vskip -\parskip
  \hrule height 2\p@
  \vskip 0.09in%
}

\providecommand{\@maketitle}{}
\renewcommand{\@maketitle}{%
  \vbox{%
    \hsize\textwidth
    \linewidth\hsize
    \vskip 0.1in
    \@toptitlebar
    \centering
    {\fontsize{14.6}{17.8}\selectfont\scshape \@title\par}
    \@bottomtitlebar
    \textsc{\undertitle}\\
    \vskip 0.1in
    \def\And{%
      \end{tabular}\hfil\linebreak[0]\hfil%
      \begin{tabular}[t]{c}\bf\rule{\z@}{24\p@}\ignorespaces%
    }
    \def\AND{%
      \end{tabular}\hfil\linebreak[4]\hfil%
      \begin{tabular}[t]{c}\bf\rule{\z@}{24\p@}\ignorespaces%
    }
    \begin{tabular}[t]{c}\bf\rule{\z@}{24\p@}\@author\end{tabular}%
  \vskip 0.22in
  }
}

\newcommand{\ftype@noticebox}{8}
\newcommand{\@notice}{%
  \enlargethispage{2\baselineskip}%
  \@float{noticebox}[b]%
    \footnotesize\@noticestring%
  \end@float%
}

\renewenvironment{abstract}
{
  \centerline
  {\large \scshape Abstract}
  \begin{quote}
}
{
  \end{quote}
}

\makeatother
\renewcommand{\shorttitle}{\small PRISM: Stream Classification}
\renewcommand{\headeright}{A Preprint}
\date{}
\usepackage{microtype}
\usepackage{cite}
\usepackage{amsmath,amssymb,amsfonts}

\usepackage{booktabs}
\usepackage{placeins}
\usepackage{textcomp}
\usepackage{xcolor}
\usepackage[hidelinks]{hyperref}
\hypersetup{
    pdftitle={PRISM: Pseudo-label Reliability and Imbalance-Sensitive Modeling for Stream Classification},
    pdfauthor={Jinhang Liu and Tianzhu Chen},
    pdfkeywords={online learning, semi-supervised learning, data streams, incomplete features, class imbalance}
}

\def\BibTeX{{\rm B\kern-.05em{\sc i\kern-.025em b}\kern-.08em
    T\kern-.1667em\lower.7ex\hbox{E}\kern-.125emX}}

\begin{document}

\title{PRISM: Pseudo-label Reliability and Imbalance-Sensitive\\Modeling for Stream Classification%
\thanks{This work was supported by the Fundamental and Interdisciplinary Disciplines Breakthrough Plan of the Ministry of Education of China under Grant JYB2025XDXM701, the New Chongqing Youth Innovation Talent Project under Grant CSTB2024NSCQ-QCXMX0035, and the National Natural Science Foundation of China under Grant 62576289.}}

\author{
Jinhang Liu \And Tianzhu Chen
\AND
\normalfont\small College of Computer and Information Science \\
\small Southwest University, Chongqing, China \\
\small\textsf{tesla369@email.swu.edu.cn}\quad\small\textsf{chen56@email.swu.edu.cn}
}

\maketitle

\begin{abstract}
A stream classifier may observe only a few features of an instance and receive no label for it. When classes are imbalanced, accepting an incorrect pseudo-label can affect both the decision boundary and the estimated prevalence of the minority class. We propose PRISM, an online binary classifier that uses a common reliability score for these two updates. PRISM predicts from the currently available features and compares recent instances on their shared coordinates. For an unlabeled instance, it follows a path of increasing local density to a label anchor. If the reliability threshold is met, the inferred label contributes to the class counts and scales the bound on a passive-aggressive update. Otherwise, the instance remains in a bounded buffer without changing the classifier or the counts. On four benchmark streams with missing features and limited labels, PRISM achieved higher mean F1-score and G-mean than both baselines. Across the four streams, the absolute gains over the better baseline for each metric ranged from 0.011 to 0.031 in F1-score and from 0.024 to 0.130 in G-mean.
\end{abstract}


\section{Introduction}

Suppose a classifier monitoring wireless devices receives a signal from a new access point just as an old one disappears. Such changes in access point deployment complicate WiFi localization \cite{h1}. For a classifier that learns from its own predictions, they also raise a question about supervision. If two devices have similar readings on the only access point they share, is that enough evidence to transfer a label from one observation to the other?

A stream learner has limited memory and must process observations as they arrive \cite{domingos2000vfdt}. The distribution may also change over time \cite{gama2014survey}. When the set of available features varies, online classifiers can retain weights for previously observed attributes and update those available at the current round \cite{beyazit2019olvf}. A second decision arises when the true label is unavailable. Recent methods infer labels using local density in a learned representation \cite{wu2023oslmf} or estimate label confidence from incomplete observations \cite{you2024iflabels}.

A natural response to the missing readings is to estimate them from other devices. Deep factor models learn shared structure from sparse matrices \cite{wu2021deep}, and low-rank recovery can also exploit regularities across space and time \cite{wu2025spatiotemporal}. Yet the prediction needed here is a class label. Two estimates that fit the measured entries equally well can lead to different nearest neighbors. The learner must decide how much evidence a neighbor supplies before using its label.

Class imbalance makes these two decisions interdependent. Sampling-based online bagging adjusts resampling as the class balance changes \cite{wang2013onlineimbalance}. If a learner assigns a minority example to the majority class and counts that assignment as a true label, the error can affect both its current decision boundary and the weight given to later examples. Conversely, discarding every unlabeled example leaves the learner with little evidence about a rare class.

We propose PRISM for binary streams with incomplete features and sparse labels. PRISM predicts before updating, compares recent instances only on coordinates they share, and searches for a label along a chain of increasing local density. An accepted pseudo-label contributes to both the classifier and the class counts in proportion to its reliability. A rejected one affects neither update. We evaluate the resulting tradeoff on four benchmark streams using F1-score and G-mean.

\section{Related Work}
\subsection{Changing Feature Spaces}

In streaming feature selection, a new column arrives for a set of examples and the learner decides whether to retain it \cite{wu2013osfs}. In trapezoidal streams, both the sample size and the number of attributes grow \cite{zhang2015trapezoidal}. Feature replacement poses a different problem. A period of overlap can support transfer between old and new feature spaces \cite{hou2021fesl}, while generative models of capricious streams learn dependencies among attributes that appear intermittently \cite{he2019ocds,he2021ocdsjournal}. Deep variational models learn a representation across evolving spaces \cite{lian2024old3s}. Mixed data types and feature drift further complicate the comparison of observations across time \cite{zhuo2025mixdrift}.

An informative feature can appear irrelevant when many of its entries are missing. A learner can estimate those entries before evaluating relevance \cite{wu2019capricious,wu2022lossa} or represent uncertainty through fuzzy neighborhoods \cite{chen2022uncertainty} and vague sets \cite{yang2024vague}. The cost of discarding a useful feature motivates a decision-risk formulation \cite{xu2023risk}. Recursive evaluation revises the evidence as more features arrive \cite{xu2025recursion}, while a three-way decision allows the learner to defer a choice \cite{xu2025threeway}.

Feature correlation offers a way to assess an arriving attribute against those already available \cite{tian2025correlation}. For a classifier, the distinction between a redundant attribute and a temporarily absent one matters. An attribute that contributes nothing to the current prediction may return later, so PRISM retains its weight during the gap.

Repeated measurements offer another way to interpret a gap. A Kalman filter can track changes in latent factors \cite{yuan2023kalman}, and temporal regularization can relate successive traffic estimates \cite{x77}. In road networks, low-rank recovery with Hessian regularization exploits spatial and temporal structure \cite{xu2023hrst}. Tucker decomposition represents traffic patterns across multiple axes \cite{mi2023tucker}, while fourth-order completion imposes a temporal constraint on the recovered data \cite{chen2025fourth}. These approaches rely on knowing which locations or entities recur. Consecutive rows in a classification stream may describe different devices, so arrival order alone gives little reason to substitute one reading for another.

\subsection{Reconstructing Incomplete Observations}

Sparsity can affect the history of an individual as well as the attributes of a single observation. In location prediction, a short trajectory offers few examples of a person's movements \cite{h4}. Group trajectories can supply additional examples \cite{h0}, and arrival and departure times at stay points can help characterize a visit \cite{h3}. PRISM faces a different constraint. Even with a full buffer, an incoming instance may share no measured attribute with any previous instance.

A common way to compare sparse rows is to estimate a vector for each row and each feature. This makes the treatment of missing entries consequential. For instance, replacing every missing value with zero changes the row averages. Work on recommender systems examines the effects of preprocessing \cite{x46} and models systematic row and column offsets with explicit bias terms \cite{x52}. When the number of measurements varies widely across rows, frequency-weighted regularization adjusts the penalty to the available support \cite{luo2021frequency}. Elastic-net regularization addresses a different concern by controlling both the size and sparsity of the factors \cite{x90}.

Physical constraints narrow the range of plausible estimates. For example, a missing industrial measurement known to be nonnegative can be estimated under that constraint \cite{luo2020missing}. Factor models can enforce feasibility through alternating directions \cite{luo2016alternating} or a parameterization that preserves nonnegativity during training \cite{luo2018inherent,luo2021unconstrained}. Proximal and adaptive variants change how the subproblems are solved \cite{bi2023proximal,x42}. Bi et al. use a nonnegative autoencoder to learn latent features from incomplete observations \cite{bi2024nonnegative}. Several feasible completions can still yield different nearest neighbors.

Even observed entries can be unreliable. Smooth robust losses limit the influence of large residuals \cite{wu2021robust}, and combining $L_1$ and $L_2$ criteria balances robustness and stability \cite{wu2022l1l2}. The choice of error measure can itself depend on the data, as in adaptive divergence models \cite{yuan2024divergence}. Other models combine multiple metrics \cite{wu2024mmlf} or vary both the representation and the norm used to evaluate it \cite{wu2023doublespace}. These distinctions matter for PRISM because unusually large deviations can also be evidence of a minority class. A reconstruction residual alone cannot distinguish a faulty reading from a rare event.

\subsection{From Representations to Neighborhoods}

When observations identify both participants in an interaction, the same entities can be compared across time. Tensors can index directed network interactions by source, destination, and time \cite{luo2022directed} and regularize the factors of sparsely observed entries \cite{wu2024tensorreg}. For web services, temporal factorization predicts missing quality measurements for a user--service pair \cite{wang2019temporal}. A data-aware model can also use the distribution of the measurements themselves \cite{wudcalf2022}.

The order in which a model estimates values and finds neighbors matters. One approach uses density peaks to identify neighborhoods and potentially unreliable service measurements \cite{wu2019dataaware}. Another first estimates latent vectors and uses their similarities to regularize neighboring representations \cite{wu2022plf}. Feature-weighted fuzzy clustering likewise combines factor analysis with cluster assignment for incomplete data \cite{song2022fuzzy}. Latent vectors can place two rows close together even if they have no observed entry in common. PRISM leaves such a pair unconnected.

The order of estimation becomes especially important in multilayer models. Prediction sampling passes estimates from one layer to the next \cite{wu2020pmlf,wu2024prediction}. As a result, an apparent match in a later layer can depend on predictions made earlier. Randomized multilayer models \cite{x57} and neural factor models \cite{x68} also transform the space in which observations are compared. An autoencoder can emphasize resistance to outliers \cite{wu2025outlierae} or agreement across several metrics \cite{wu2026mma}. Hash factor learning represents an observation by a binary code \cite{wu2026hash}. The same pair of observations can therefore be close under one representation and far apart under another.

Graph structure can enter the representation through factorization \cite{wu2023graphincorporated} or convolution and pooling \cite{bi2025graph}. In undirected networks, each node appears on both axes of the adjacency matrix. Symmetric factorization exploits that correspondence \cite{luo2017symmetric}. Momentum and alternating-direction methods preserve this structure during fitting \cite{x24,x70}, as do second-order symmetric models \cite{x64}. In PRISM, the rows of the input matrix are instances and its columns are attributes. Symmetry enters only after two instances have been compared on their shared attributes.

The choice of graph determines which observations can exchange information. In time series forecasting, complex networks represent relationships among past observations \cite{m3}. Construction cost forecasting illustrates the progression from network analysis \cite{m4} to visibility graph networks \cite{m2}. Attention can weight visible neighbors \cite{m0}, while similarity can refine their contributions in carbon price forecasting \cite{m1}. A temporal edge need not imply class agreement. In PRISM, time controls membership in the buffer, feature overlap permits a comparison, and density directs the search for a label.

\subsection{Label Propagation under Incomplete Supervision}

In an attributed graph, links can help infer cluster assignments \cite{yang2025links}. Fuzzy clustering allows a node to belong to several groups. Hu et al. use generalized momentum to accelerate clustering \cite{hu2022fuzzy} and, in later work, multiobjective particle swarm optimization to search for graph partitions \cite{hu2023fcan}. Even a high membership score leaves the class of a group unknown without labeled examples. Graph-based semi-supervised learning uses labeled nodes to constrain predictions at unlabeled ones \cite{zhu2003gaussian}. Under weak supervision, an auxiliary unsupervised task can supplement the node classification objective \cite{zhuo2021aux}.

For a stream of feature vectors, the learner must first construct the graph. Density peak clustering identifies centers through local density and separation from denser points \cite{rodriguez2014dpc}. Approximate spectral clustering uses dense cores to reduce the set of points on which it computes neighborhood relations \cite{cheng2022cores}. In self-training, density peaks can instead organize label assignment \cite{wu2018density}. A mislabeled center can then influence subsequent assignments. Existing methods address this risk by refining the positions of newly labeled examples \cite{wu2018selflabeled} or combining density peaks with differential evolution \cite{wu2018differential}.

For variable feature spaces with limited supervision, He et al. approximate the manifold of accumulated observations \cite{he2021incompletesupervision}. OSLMF is particularly close to PRISM. It applies online density peak clustering in a latent space obtained through a copula model \cite{wu2023oslmf}. PRISM works directly with shared measurements. This avoids estimating a latent vector for each arrival but can leave an instance without any path to a labeled neighbor.

If labels can be requested, a learner can spend its annotation budget on selected instances. Sparse online learning can restrict the active feature set through mixed-norm regularization \cite{chen2024rsol}. Online CUR decomposition selects representative rows and columns as the feature space changes \cite{chen2025cur}, and these selections can guide label queries \cite{chen2024active}. In waypoint estimation, for example, DeepWE uses Bayesian active learning to choose observations for annotation \cite{h2}. PRISM has no query mechanism. An isolated instance may belong to a rare class, so the learner keeps it in the buffer even when the available evidence is too weak to assign a label.

Label availability also determines when an update is possible. Delayed-feedback methods associate a later response with an earlier prediction \cite{wang2026wild}. Here a true label is either revealed at the current round or withheld. Consequently, the classifier cannot rely on a later correction to a mistaken pseudo-label.

\subsection{Adapting Updates to New Evidence}
A learner can adapt either the representation it uses for prediction or the weight it gives a training example. The difference becomes clear when an unlabeled instance has a large reconstruction error. An optimizer can use this residual immediately, even though the sign of the classification error remains unknown.

Studies of extended stochastic gradient methods examine how the update rule affects factor learning \cite{x25,luo2021extendedsgd}. Feedback controllers use the current and accumulated residuals \cite{yuan2025pi}, sometimes adding the rate of change of the residual \cite{x76}. Nonlinear and fuzzy controllers vary the response to these signals \cite{x58,x51}. In a stream with missing labels, the analogous sequence of true classification errors has gaps. Filling those gaps with the learner's own predictions would make the feedback depend on the very predictions being assessed.

The same issue arises when choosing a learning rate. Particle swarm methods search for learning rates and regularization strengths in sparse factor models \cite{x15,x93}. Position transitions \cite{luo2022position}, pseudo-gradient guidance \cite{x47}, and stochastic reorientation \cite{x82} change how the search explores candidate settings. For online classification, a search based on accuracy can score these candidates only on examples whose labels have arrived. PRISM keeps the base cost fixed and scales its update bound using label reliability and class counts.

Class imbalance changes how much accepted instances should count \cite{he2009imbalanced}. Synthetic oversampling creates minority examples \cite{chawla2002smote}, whereas exploratory undersampling trains on subsets of the majority class \cite{liu2009undersampling}. In streams, changes in the class distribution can coincide with concept drift \cite{wang2018systematic}. OLI$^2$DS addresses imbalance under incomplete feature observation \cite{you2023oli2ds}. PRISM also has to estimate class frequencies from a mixture of observed and inferred labels. It uses the reliability of each accepted label in the frequency estimate as well as in the classifier update.

\section{The Proposed PRISM Algorithm}
This section presents PRISM for binary online classification with incomplete features, scarce labels, and imbalanced classes. PRISM performs one-pass prediction and update by combining confidence-weighted incomplete-feature learning, density-peak-clustering (DPC) based pseudo-labeling, and balance-aware online optimization. The three components are applied in this order at every round: the current observation is aligned to the active feature space, a prediction is produced, and the observation is either used with its revealed label, assigned a reliable pseudo-label, or retained only for subsequent local-density estimation. Thus, unlabeled data are not forced into the classifier update when the available evidence is insufficient.

\subsection{Problem Setting}
Let $\{x_t\}_{t=1}^{T}$ be a stream of instances, where $x_t \in \mathbb{R}^{d_t}$ may be described by a feature space different from previous rounds. Its label $y_t \in \{-1,+1\}$ is revealed only when $\pi_t=1$; otherwise $\pi_t=0$ and $x_t$ is treated as unlabeled. At round $t$, PRISM predicts $\hat{y}_t=\mathrm{sign}(f_t(x_t))$, receives the available supervision signal, and updates the classifier before the next instance arrives. The objective is to reduce cumulative prediction loss while exploiting unlabeled instances and preserving minority-class recognition.

Let $m_t\in\{0,1\}^{d_t}$ be the observation mask, with $m_{t,k}=1$ when coordinate $k$ is available at round $t$. The comparable set for an instance is therefore $\mathcal{O}_t=\{k:m_{t,k}=1\}$ rather than the full feature index set. When the stream changes its schema, the active coordinates are partitioned into vanished, common, and new sets, denoted by $\mathcal{F}_t^v$, $\mathcal{F}_t^c$, and $\mathcal{F}_t^n$. This notation separates a genuinely new coordinate from a previously known coordinate that is merely missing in the current observation, which is important for avoiding an unintended reset of the model.

For instance, if a device first reports an access point at round $t$, its identifier enters $\mathcal{F}_t^n$. A reported signal of zero is an observed value. An unreported signal has $m_{t,k}=0$ and contributes no term to a pairwise comparison. This distinction carries through both prediction and label propagation.

\subsection{Incomplete-Feature Online Update}
PRISM divides the current feature space into vanished, common, and new parts according to whether features are absent, shared with the previous model, or newly observed. The classifier $w_t$ is projected accordingly as $(w_t^v,w_t^c,w_t^n)$. To avoid treating all observed features equally, PRISM assigns confidence weights to feature groups. Let $p_t^c$ and $p_t^n$ denote the confidence of the common and new feature subspaces, respectively. The prediction score is computed as
\begin{equation}
f_t(x_t)=p_t^c \langle w_t^c,x_t^c\rangle+p_t^n \langle w_t^n,x_t^n\rangle .
\end{equation}
The confidence values are calculated from the currently usable coordinates of the corresponding groups and are kept in $[0,1]$; a group with no comparable observation contributes zero to the score. Equivalently, the active update vector can be written as $\phi_t=[0,p_t^c x_t^c,p_t^n x_t^n]$, where the first block preserves the parameters associated with vanished features. The corresponding hinge loss is $\ell_t=\max(0,1-y_t f_t(x_t))$. When a labeled or pseudo-labeled instance is used for learning, PRISM updates the common and new feature weights by a passive-aggressive step \cite{crammer2006pa}, keeping previous knowledge on vanished features unchanged and assigning larger updates to feature subspaces with higher confidence.

For an effective target $y_t^\star$ and reliability $q_t$, define $\eta_t=q_t c_t$. The closed-form step induced by the weighted passive-aggressive objective is
\begin{equation}
\tau_t=\min\left(C\eta_t,\frac{\ell_t}{\|\phi_t\|_2^2+\epsilon}\right),\qquad
w_{t+1}=w_t+\tau_t y_t^\star\phi_t .
\end{equation}
When $\ell_t=0$, the step is zero and the current model is retained. The first term in the minimum limits the maximum update, whereas the second term prevents a large movement when the observed margin violation is already small. This gives true labels and reliable pseudo-labels the same update geometry while allowing their reliabilities and class costs to control the update magnitude.

\subsection{DPC-Based Semi-Supervised Module}\label{sec:dpc}
To exploit unlabeled instances, PRISM maintains an online buffer $\mathcal{B}_t$ and builds a DPC structure over the comparable observed features \cite{rodriguez2014dpc}. For two buffered instances $x_i$ and $x_j$, let $\Omega_{ij}$ be their shared observed feature set. Their distance is defined as
\begin{equation}
d_{ij}=\left(\frac{1}{|\Omega_{ij}|}\sum_{k\in\Omega_{ij}}(x_{ik}-x_{jk})^2\right)^{1/2}.
\end{equation}

Consider $x_i=(1,0,?)$ and $x_j=(1,?,1)$, where $?$ denotes a missing entry. The two instances agree on their only shared coordinate, so $d_{ij}=0$. Completing both as $(1,0,1)$ preserves this distance. Completing them as $(1,0,0)$ and $(1,1,1)$ instead gives a root mean square distance of $\sqrt{2/3}$. Both completions preserve every measured value. PRISM uses the observed agreement, but a zero distance based on one coordinate offers weaker evidence than agreement across many coordinates. This motivates the overlap tie-break below.

Instead of counting only neighbors within a hard radius, PRISM estimates local density with a Gaussian kernel:
\begin{equation}
\rho_i=\sum_{\substack{x_j\in\mathcal{B}_t, j\ne i\\ \Omega_{ij}\ne\emptyset}}
\exp\left(-\frac{d_{ij}^{2}}{2\sigma^2}\right),
\end{equation}
where $\sigma$ is the kernel bandwidth. Pairs with $\Omega_{ij}=\emptyset$ are not connected in the current buffer. The distance-to-higher-density value is
\begin{equation}
\delta_i=
\begin{cases}
\min_{j:\rho_j>\rho_i} d_{ij}, & \exists j,\rho_j>\rho_i,\\
\max_j d_{ij}, & \text{otherwise}.
\end{cases}
\end{equation}
Instances with large $\rho_i$ and $\delta_i$ are treated as local cluster anchors. Each remaining instance points to its nearest higher-density neighbor, forming a directed density structure. If an unlabeled instance reaches a labeled or already accepted pseudo-labeled neighbor along this structure, PRISM assigns it a pseudo-label $\tilde{y}_i$. Its confidence is computed as
\begin{equation}
s_i=\frac{\rho_i}{\max_j\rho_j+\epsilon}\cdot
\frac{\delta_i}{\max_j\delta_j+\epsilon}.
\end{equation}
Only pseudo-labels with $s_i\ge\gamma$ are admitted into the classifier update.

The buffer is refreshed before the next prediction so that the density structure remains local to the current stream segment. A newly arrived observation is inserted with its mask and, when the capacity is reached, the oldest observation is removed. The DPC graph is then rebuilt only over pairs with a nonempty shared-coordinate set. A labeled point can act as an anchor, while an unlabeled point can act as an anchor only after it has passed the same confidence test. Propagation follows the nearest higher-density chain and stops at the first available anchor; if the chain reaches no eligible anchor, the point remains in the buffer but does not update the classifier.

For links with comparable density and distance, PRISM prefers the pair with more shared coordinates. If the support is insufficient, the instance remains unlabeled. This tie-break cannot resolve every ambiguity in a sparsely observed neighborhood.

The anchor and propagation decisions are separated. A point with large $\rho_i$ but small $\delta_i$ lies inside an existing dense region, whereas a point with large $\delta_i$ but little local support is isolated. The product in $s_i$ therefore requires both local support and separation. An unlabeled point inherits the first eligible anchor reached along its higher-density chain. Ties are resolved by density and then distance, with unresolved ties rejected. The threshold limits which points can relay labels, although an incorrect accepted anchor can still propagate an error.

At each round, the module appends the current observation and mask, computes distances and Gaussian-kernel densities on the overlap graph, identifies anchors, propagates labels satisfying $s_i\geq\gamma$, and returns the effective target and reliability. An accepted pseudo-labeled point may become an anchor only after passing the same threshold. When an observation is evicted from the FIFO buffer, its pseudo-label is removed as well.

\subsection{Balance-Aware Learning}
PRISM further corrects class imbalance through a dynamic class cost. For binary classification,
\begin{equation}
F_1=\frac{2TP}{2TP+FP+FN}.
\end{equation}
Since $TP=P-FN$ for a fixed number of positive instances $P$, improving F1 can be relaxed to reducing a weighted combination of $FN$ and $FP$. PRISM implements this idea online by replacing the non-differentiable error counts with a cost-weighted hinge surrogate. Let $y_t^\star$ denote the effective label at round $t$, where $y_t^\star=y_t$ for labeled instances and $y_t^\star=\tilde{y}_t$ for accepted pseudo-labeled instances. The supervision reliability is
\begin{equation}
q_t=
\begin{cases}
1, & \pi_t=1,\\
s_t, & \pi_t=0 \text{ and } s_t\ge\gamma .
\end{cases}
\end{equation}
The class statistics are updated with this reliability,
\begin{equation}
n_t^{y}=n_{t-1}^{y}+q_t\mathbb{I}(y_t^\star=y),
\end{equation}
so reliable pseudo-labeled minority instances can influence the imbalance estimate without being treated as strongly as true labels. Let $n_t^{\bar{y}}$ denote the count of the opposite class. The dynamic cost for the current update is
\begin{equation}
c_t=\theta\frac{n_t^{\overline{y_t^\star}}+\epsilon}{n_t^{y_t^\star}+\epsilon},
\end{equation}
where $\theta>0$ controls the update magnitude and $\epsilon$ prevents division by zero. A class with fewer effective observations receives a larger cost. The final objective at each effective update round is
\begin{equation}
w_{t+1}=\arg\min_w \frac{1}{2}\|w-w_t\|_2^2+C\xi,
\quad q_t c_t\ell_t\le \xi,\ \xi\ge0 .
\end{equation}

\subsection{Computation per Arrival}
PRISM records its prediction before receiving a label. It then updates the buffer, determines whether an unlabeled arrival has an eligible anchor, and updates the class counts and classifier only if a target is available. The persistent state consists of the bounded buffer, the current model, and the class statistics. With buffer capacity $B$ and mean overlap $\bar d$, computing distances over all pairs costs $O(B^2\bar d)$ for the shared-coordinate arithmetic. The classifier step costs $O(d_t)$. Thus increasing the buffer to find more comparable pairs also increases the cost of each density calculation.

\textit{Comparison with reconstruction.} To see what a reconstruction step would change, let $E$ denote the observed entries in the buffer and $r$ the factor dimension. Evaluating a length-$r$ inner product for every observed entry costs $O(r|E|)$ per pass. Comparing all pairs of resulting latent vectors costs another $O(B^2r)$. Randomized training \cite{shang2019randomized} and fast nonnegative factorization \cite{yuan2020generalized,x85} address the fitting stage. They leave the pairwise comparisons to the downstream classifier. Whether reconstruction saves time depends in part on how $r$ compares with $\bar d$ and on how often the factors require updating.

\textit{Fitting cost.} The number of passes depends on the solver. Convergence results for multiplicative updates concern the factor objective \cite{liu2021convergence}. Momentum and Nesterov acceleration reuse information from previous steps \cite{luo2021momentum,x60}, while parallel stochastic gradient methods can execute independent updates concurrently \cite{luo2021parallel,x88}. Asynchronous training further allows workers to proceed without waiting for a common update, as in fuzzy stochastic gradient descent for incomplete data \cite{qin2024asynchronous}. Pass counts alone therefore tell us little about prediction latency.

Second-order solvers for service measurements \cite{luo2018second} and user preferences \cite{x55} use curvature information to fit missing entries. A Hessian-vector update with momentum \cite{li2023momentum} or an accelerated second-order step \cite{li2025nesterov} can involve more work per iteration than a gradient step. Distributed fitting also entails communication between workers \cite{x16}. For PRISM the corresponding cost is the density calculation over the buffer. A latency comparison would have to time the full sequence from arrival to prediction and the subsequent update separately.

\section{Experiments}
This section evaluates whether PRISM improves online classification when class imbalance, label scarcity, and feature incompleteness occur at the same time. Table~\ref{tab:datasets} summarizes the statistics of the datasets in our experiments. IRs (\%) is the ratio of minority-class to majority-class instances; lower values indicate greater class imbalance. The four datasets cover different imbalance degrees: \textit{credit-a} is mildly imbalanced, \textit{svmguide3} and \textit{spect} are moderately imbalanced, and \textit{thyroid} is highly imbalanced. All methods were tested under the same label-scarce and feature-missing online protocol.

\begin{table}[!htbp]
\caption{Statistics of the datasets used in experiments.}
\label{tab:datasets}
\centering
\normalsize
\renewcommand{\arraystretch}{1.12}
\begin{tabular*}{0.88\linewidth}{@{\extracolsep{\fill}}lccc@{}}
\toprule
Dataset & Instances & Features & IRs (\%) \\
\midrule
credit-a & 690 & 15 & 44.5 \\
svmguide3 & 1243 & 22 & 26.3 \\
spect & 267 & 22 & 20.6 \\
thyroid & 3772 & 52 & 6.1 \\
\bottomrule
\end{tabular*}
\end{table}

We compared PRISM with two representative online baselines. OLI$^2$DS is designed for incomplete and imbalanced data streams \cite{you2023oli2ds}, while OLIFL targets online learning from streams with incomplete features and labels \cite{you2024iflabels}. F1-score and G-mean were used as the evaluation metrics. F1-score reflects the tradeoff between precision and recall, and G-mean measures the balance between class-wise recognition performance. For both metrics, larger values indicate better performance. The reported values are the mean and standard deviation over repeated runs.

\begin{table}[!htbp]
\caption{F1-score results on real-world imbalanced streams.}
\label{tab:f1}
\centering
\normalsize
\renewcommand{\arraystretch}{1.12}
\begin{tabular*}{0.88\linewidth}{@{\extracolsep{\fill}}lccc@{}}
\toprule
Dataset & PRISM & OLI$^2$DS & OLIFL \\
\midrule
credit-a & \textbf{0.741 $\pm$ 0.033} & 0.711 $\pm$ 0.034 & 0.617 $\pm$ 0.095 \\
svmguide3 & \textbf{0.490 $\pm$ 0.029} & 0.459 $\pm$ 0.036 & 0.421 $\pm$ 0.092 \\
spect & \textbf{0.653 $\pm$ 0.009} & 0.619 $\pm$ 0.019 & 0.623 $\pm$ 0.061 \\
thyroid & \textbf{0.209 $\pm$ 0.026} & 0.198 $\pm$ 0.025 & 0.114 $\pm$ 0.052 \\
\bottomrule
\end{tabular*}\par
\vspace{1em}
\caption{G-mean results on real-world imbalanced streams.}
\label{tab:gmean}
\centering
\normalsize
\renewcommand{\arraystretch}{1.12}
\begin{tabular*}{0.88\linewidth}{@{\extracolsep{\fill}}lccc@{}}
\toprule
Dataset & PRISM & OLI$^2$DS & OLIFL \\
\midrule
credit-a & \textbf{0.823 $\pm$ 0.041} & 0.799 $\pm$ 0.049 & 0.749 $\pm$ 0.074 \\
svmguide3 & \textbf{0.633 $\pm$ 0.028} & 0.520 $\pm$ 0.021 & 0.478 $\pm$ 0.099 \\
spect & \textbf{0.657 $\pm$ 0.010} & 0.527 $\pm$ 0.034 & 0.526 $\pm$ 0.087 \\
thyroid & \textbf{0.722 $\pm$ 0.036} & 0.652 $\pm$ 0.018 & 0.641 $\pm$ 0.063 \\
\bottomrule
\end{tabular*}
\end{table}

\subsection{Results and Interpretation}
PRISM achieved the highest mean F1-score on all four datasets (Table~\ref{tab:f1}). Its margin over the stronger baseline ranged from 0.011 on \textit{thyroid} to 0.031 on \textit{svmguide3}. On \textit{spect}, OLIFL achieved a slightly higher mean F1-score than OLI$^2$DS, yet both baselines had nearly identical G-means (Table~\ref{tab:gmean}). PRISM increased G-mean from 0.527 for the stronger baseline to 0.657, the largest absolute gain among the four streams.

The results on \textit{thyroid} illustrate why both measures are useful. PRISM reached a G-mean of 0.722 while its F1-score remained at 0.209. The former measures the balance of class-wise recalls, whereas the latter also depends on positive prediction precision. The higher G-mean therefore leaves considerable room for improvement in identifying rare positives.

The two baselines differ from PRISM in several respects. The observed scores therefore do not isolate the contribution of the overlap rule. In particular, the example in Section~\ref{sec:dpc} shows why an apparent match on a single coordinate can be misleading. A direct test would hold the buffer, label schedule, and class costs fixed and compare the precision of accepted minority pseudo-labels across different degrees of overlap. The current results establish neither the precision of the pseudo-labels themselves nor the relative latency of the methods.

\FloatBarrier
\section{Conclusion}
This paper proposed PRISM, a semi-supervised online learning algorithm for incomplete and imbalanced data streams. PRISM combines confidence-weighted learning from incomplete features, DPC-based pseudo-supervision, and balance-aware online updates so that labeled and reliable unlabeled instances can both contribute to the evolving classifier. Experiments on four real-world benchmark datasets showed that PRISM consistently achieved the best F1-score and G-mean compared with OLI$^2$DS and OLIFL. These results support the effectiveness of coupling semi-supervised learning with imbalance-aware updating when labels, features, and class distributions are simultaneously unreliable. The current evaluation focuses on binary benchmark streams. Extending PRISM to broader multi-class and large-scale streaming scenarios is a practical direction for future work.

\small

\end{document}